\documentclass[10pt,twocolumn,letterpaper]{article}

\usepackage[pagenumbers]{cvpr} %

\usepackage{tikz}
\usetikzlibrary{arrows.meta,calc,positioning}
\newcommand{\fireemoji}{%
  \includegraphics[height=1.5em]{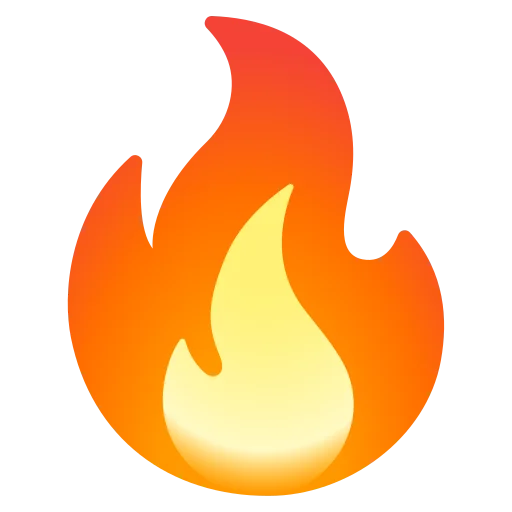}%
}
\newcommand{\snowemoji}{%
  \includegraphics[height=1.5em]{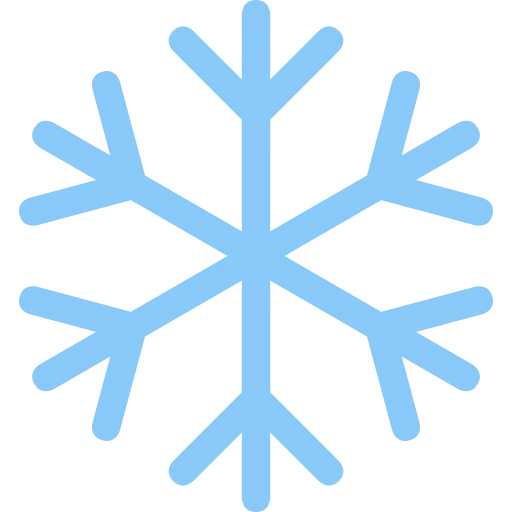}%
}

\usepackage{microtype}

\renewcommand{\paragraph}[1]{\vspace{.5em}\noindent\textbf{#1.}}

\usepackage{soul}
\usepackage{xcolor}
\setuldepth{foobar}

\newcommand{\marker}[2]{%
  \begingroup
  \setlength{\fboxsep}{0.5pt}%
  \colorbox{#1}{#2}%
  \endgroup
}

\definecolor{cvprblue}{rgb}{0.21,0.49,0.74}
\usepackage[pagebackref,breaklinks,colorlinks,allcolors=cvprblue]{hyperref}
\usepackage{graphicx}

\title{VGGT-$\Delta$: 3D Change Detection Made Easy}

\author{
Elías Masquil$^{1}$ \quad
Roger Marí$^{2}$ \quad
Luca Savant Aira$^{3}$ \quad
Thibaud Ehret$^{4}$ \\
Nicolás Violante$^{5}$ \quad
Pablo Musé$^{1,6}$ \quad
Gabriele Facciolo$^{6,7}$ \\[4pt]
{\small $^{1}$IIE, Facultad de Ingeniería, Universidad de la República, Uruguay} \\
{\small $^{2}$Eurecat, Centre Tecnològic de Catalunya, Barcelona, Spain} \\
{\small $^{3}$Politecnico di Torino, Italy \quad
$^{4}$AMIAD, France} \\
{\small $^{5}$LIGM, CNRS, Univ Gustave Eiffel, ENPC, Institut Polytechnique de Paris, France} \\
{\small $^{6}$Université Paris-Saclay, CNRS, ENS Paris-Saclay, Centre Borelli, France} \\
{\small $^{7}$Institut Universitaire de France}
}

\begin{document}
\maketitle
\begin{abstract}
We introduce the VGGT-$\Delta$ model, a simple yet effective method for detecting changes between two unposed RGB images. VGGT-$\Delta$ achieves state-of-the-art performance across change-detection benchmarks and localizes the detected changes in both 2D and 3D. We leverage the geometry and visual representations from a frozen foundation model, and train lightweight feature adapters to transform single-image and joint pair features into a change-detection representation. We further improve this representation by incorporating explicit geometry-aligned feature differences and additional scalar cues that capture geometric and feature consistency. A trainable Dense Prediction Transformer (DPT) decoder combines these signals to predict change masks for both views. Our model is trained using only change-mask supervision from entirely synthetic datasets: KC-3D and a novel dataset we introduce, KC-3D-Hard, covering object removal, movement, replacement, and hinged-door motion. VGGT-$\Delta$ surpasses the previous state-of-the-art, SceneDiff, across pairwise and multi-view benchmarks. It achieves 86.4 AP50 on RC-3D (+21.1 points), 49.3\%/38.3\% foreground IoU on SceneDiff’s varied/kitchen subsets (+10.2/+17.5 points), and 49.9\% mean-image IoU on PASLCD (+2.6 points). Code, model checkpoints, and the KC-3D-Hard dataset will be available at \url{https://centreborelli.github.io/vggt-delta}
\end{abstract}

\section{Introduction}
\label{sec:intro}

\begin{figure}[t]
  \centering
  \includegraphics[width=.49\linewidth]{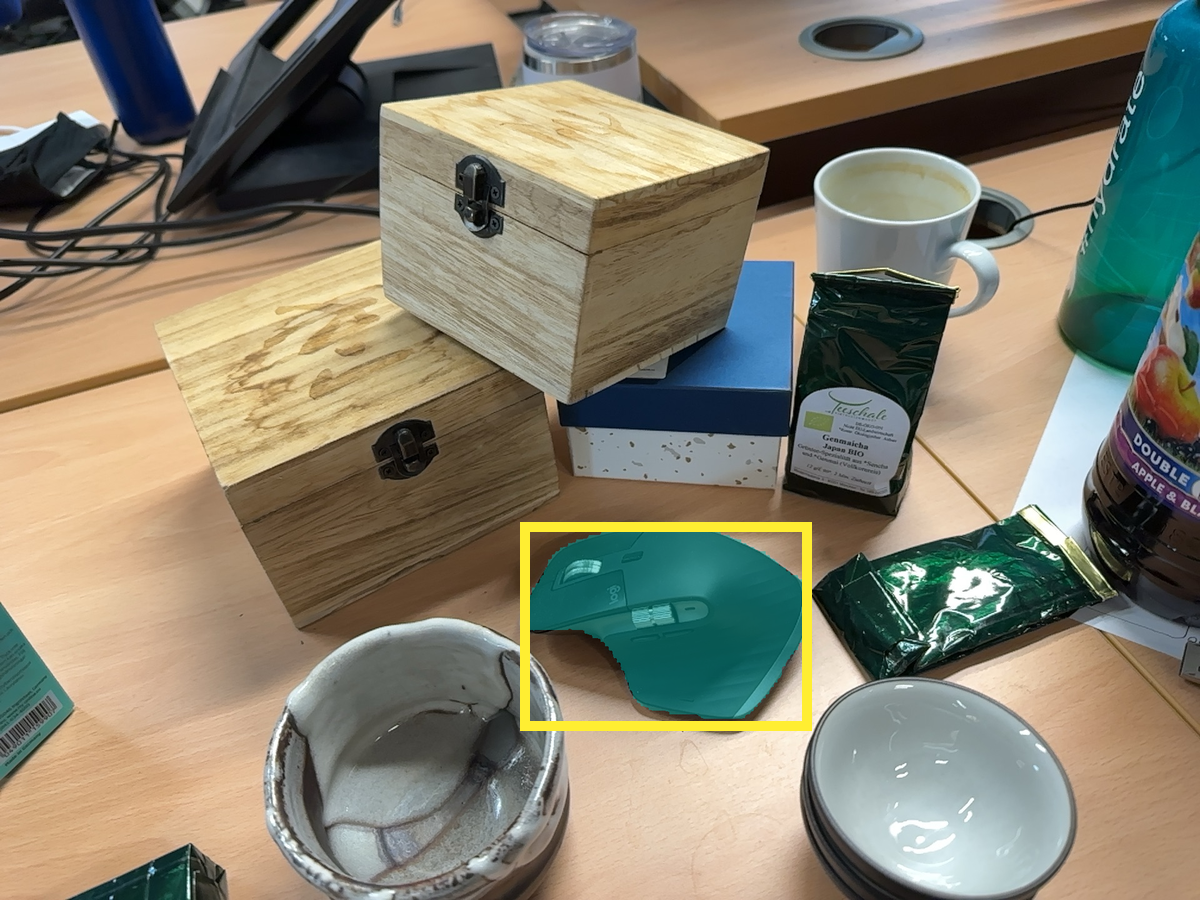}\hfill
  \includegraphics[width=.49\linewidth]{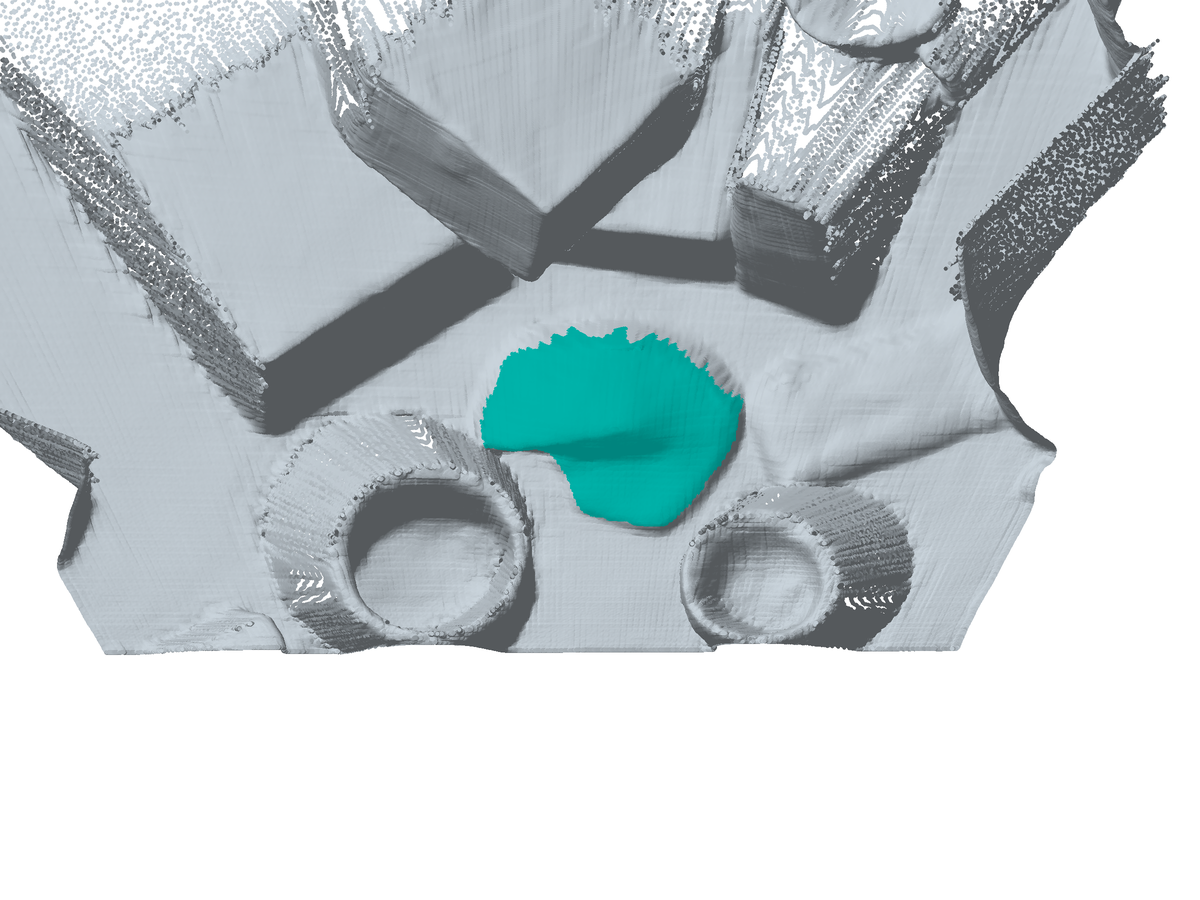}

  \vspace{1mm}
  \includegraphics[width=.49\linewidth]{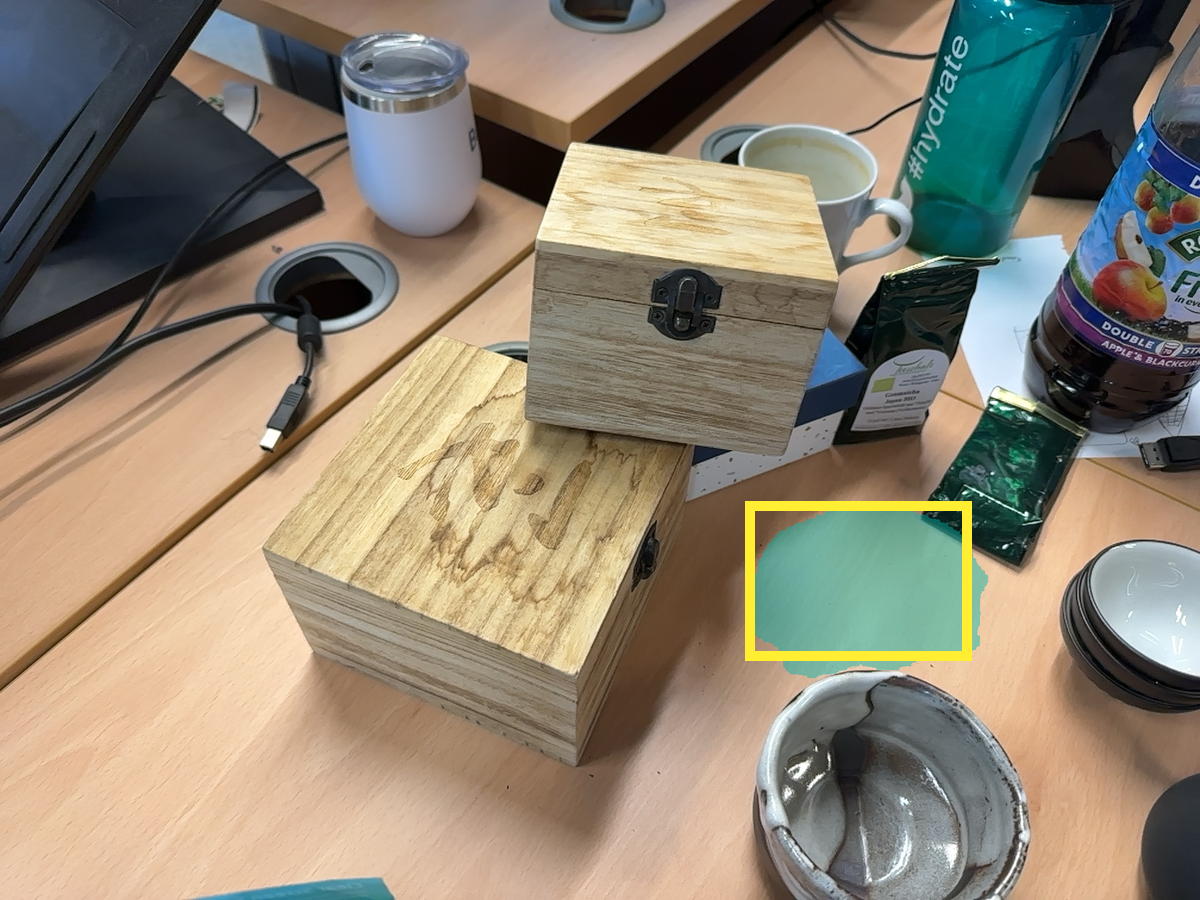}\hfill
  \includegraphics[width=.49\linewidth]{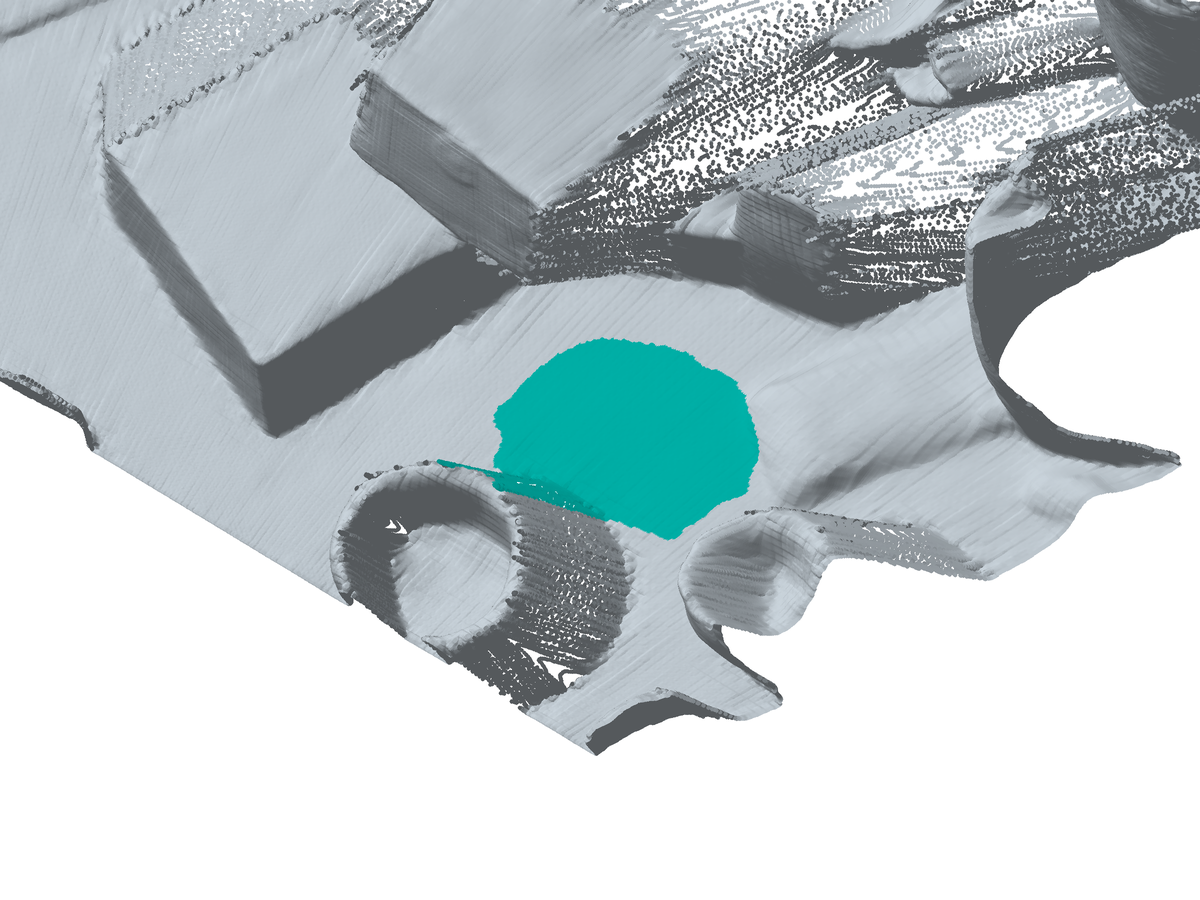}
  \caption{\textbf{Change localization on RC-3D}~\cite{sachdeva2023change} (part3\_012). Left: Ground-truth bounding boxes \marker{yellow!60}{(yellow)}
  and VGGT-$\Delta$ predicted masks \marker{teal!35}{(teal)}.
  Right: \marker{teal!35}{Predicted change}
  on shaded 3D geometry.}
  \label{fig:teaser}
\end{figure}

Detecting changes in a 3D scene from only two images in the wild is a challenging problem. The two images can be captured from different viewpoints and at different times, exhibiting large differences in illumination, appearance, occlusions, and visible scene content. A change detection method must distinguish appearance variations from actual physical changes in the scene. Beyond localizing the changes in the two images, recovering their geometry (Fig.~\ref{fig:teaser}) is useful, as it enables 3D reasoning and visualization, with applications in robotics~\cite{rashid2024lifelong}, remote sensing~\cite{zheng2021change, zheng2024segment}, and scene understanding~\cite{adam2022objects}.

Early methods required multiple views at each time
to estimate the structure of the scene and detect changes~\cite{sakurada2013detecting}. Later work detected changes from a single image pair by detecting and matching objects across views~\cite{doi2022detecting}.
More recently, CYWS-3D~\cite{sachdeva2023change} pioneered the use of estimated 3D geometry to align visual features across viewpoints, decoding their differences to predict bounding boxes around changes.

Since then, foundation models for image-based 3D reconstruction have progressed significantly. In particular, models such as VGGT-$\Omega$~\cite{wang2026vggt} can directly recover depth and camera parameters from a set of RGB images, providing the geometry needed to establish correspondences between different views. At the same time, self-supervised models such as DINOv3~\cite{simeoni2025dinov3} provide strong visual features that remain informative under large changes in viewpoint and appearance. Building on these advances, SceneDiff~\cite{wu2026scenediff} achieves state-of-the-art performance by combining multiple pretrained foundation models for geometry, visual features, and segmentation to detect changes through region-level scoring. This raises a natural question: Can we instead learn a dense change predictor using the representations of a single 3D foundation model?

To this end, we introduce VGGT-$\Delta$, a method that leverages the geometry and visual representations of a single frozen 3D foundation backbone to detect changes between two unposed RGB images. We adopt VGGT-$\Omega$ as our backbone, while showing that the proposed method also generalizes to visual representations from other foundation models. Lightweight feature adapters transform single-image and joint features into a change-detection representation, which we enrich with geometry-aligned and locally soft-matched feature differences, alongside cues capturing geometric consistency and visual similarity. A compact DPT decoder fuses these signals across multiple feature levels to predict dense change masks for both views. Only the adapters and decoder are trained (4.37M parameters), using change-mask supervision alone, without requiring depth or camera poses.

In the proposed approach, training is performed only on synthetic data: KC-3D \cite{sachdeva2023change} and KC-3D-Hard, an extension of KC-3D that we introduce in this work, covering a wider range of change scenarios, also based on the Kubric data generator \cite{greff2021kubric}. Despite being trained solely on synthetic data, VGGT-$\Delta$ generalizes directly to real images without target-data fine-tuning. When validation data is available, further gains can be achieved by calibrating dataset-specific detection thresholds without additional training. We conduct ablations, showing the benefit of additional training data to obtain stronger downstream generalization capabilities.

We evaluate our method on both two-view (KC-3D, KC-3D-Hard, and RC-3D \cite{sachdeva2023change}) and multi-view (PASLCD~\cite{galappaththige2025multi}, and SceneDiff~\cite{wu2026scenediff}) change detection benchmarks. We compare VGGT-$\Delta$ against state-of-the-art methods with publicly available implementations, including the two-view methods CYWS~\cite{sachdeva2023change2d} and CYWS-3D~\cite{sachdeva2023change}, as well as SceneDiff~\cite{wu2026scenediff}, which supports both two-view and multi-view detection. We additionally evaluate Qwen3.8-27B~\cite{qwen38} as a zero-shot VLM baseline. On RC-3D, our method achieves 86.4 AP50 (+21.1 points over SceneDiff), and 94.3 AP50 on nearly aligned pairs. Our multi-view extension achieves 49.3\% and 38.3\% foreground IoU on SceneDiff's varied and kitchen subsets (+10.2 and +17.5 points over SceneDiff), and 49.9\% mean-image IoU on PASLCD (+2.6 points). On PASLCD, we also evaluate the methods in the two-view setting, using a single reference-query pair per prediction, without the multi-view aggregation. Our method achieves 40.2\% and 47.7\% mean-image IoU with real and rendered references, respectively, surpassing SceneDiff on the same pairs by 9.6 and 7.7 points.

In summary, our main contributions are:
\begin{itemize}
    \item We introduce KC-3D-Hard, a two-view change detection
    dataset covering object removals, movements, replacements,
    and motion of hinged doors under
    viewpoint, appearance, and illumination variations.
    \item We introduce VGGT-$\Delta$, an end-to-end model
    that leverages the geometry and visual
    features of a single frozen 3D foundation backbone and a compact decoder to localize physical
    changes between two unposed RGB images in both 2D and 3D.
    Trained solely on synthetic data, it achieves
    state-of-the-art results on multiple benchmarks.
\end{itemize}

\section{Related work}
\label{sec:related}

\subsection{2D change detection}
Early deep learning approaches to change detection used
Siamese fully convolutional networks~\cite{daudt2018fully},
trained end-to-end to predict dense change maps from
registered image pairs by concatenating or differencing
their features. CYWS~\cite{sachdeva2023change2d} relaxes the alignment
requirement, allowing affine transformations and modest viewpoint changes between
images. Trained on a large dataset of synthetic object removals, it uses co-attention to learn
implicit correspondences between images, demonstrating
strong transfer to real images.
Subsequent work~\cite{nguyen2025improving} extends CYWS
with correspondence supervision and matching-based
post-processing to reduce false positives.
Segment Any Change~\cite{zheng2024segment} introduces a
training-free change segmentation method based on foundation
models, adapting Segment Anything Model (SAM)~\cite{kirillov2023segment} features to detect changes in registered remote sensing images.

\subsection{3D change detection}
\paragraph{Two-view methods}
CYWS-3D~\cite{sachdeva2023change} extends pairwise change
detection to 3D scenes with significant viewpoint changes.
It estimates depth and image correspondences to align
DINO~\cite{caron2021emerging} features before predicting
bounding boxes. Trained on synthetic pairs with
ground-truth geometry, it requires only RGB images at
inference, although performance improves when ground-truth
depth is available. Like CYWS-3D, we train exclusively on synthetic pairs.
However, our method obtains both geometry and visual features from
a single frozen backbone, without requiring ground-truth
depth, poses, or correspondences during training.
GOLDILOCS~\cite{friedlander2026goldilocs}, a training-free
method, uses MASt3R~\cite{leroy2024mast3r} to estimate
cameras and dense 3D pointmaps. It renders the scene content shared by both observations
from the post-change viewpoint, and then detects changes using SAM2~\cite{ravi2025sam} mask
tracking and SSIM comparisons.

\paragraph{Multi-view methods}
Building on recent advances in 3D reconstruction,
multi-view methods compare two image sequences captured
before and after changes to a scene.
3DGS-CD~\cite{lu20253dgs} compares post-change images
with renderings of a pre-change 3D Gaussian Splatting (3DGS)~\cite{kerbl3Dgaussians} reconstruction
from the same viewpoints, then fuses object masks across
views. MV3DCD~\cite{galappaththige2025multi} directly learns change
channels in a 3DGS representation of the scene, while
O-SCD~\cite{galappaththige2026changes} extends this approach
to online inference through self-supervised fusion of
change cues.
SceneDiff~\cite{wu2026scenediff} combines geometry estimates from the 3D foundation model $\pi^3$~\cite{wang2026pi3} with
DINOv3 features and SAM masks to score changes at the
region level and associate changed objects across views, without additional training. It achieves state-of-the-art results both on two-view and multi-view benchmarks.
In contrast, we learn dense change maps directly from
geometry-aware backbone features, without relying on a separate segmentation model.

\paragraph{Concurrent work}
Like VGGT-$\Delta$, Argos~\cite{xu2026argos} adapts frozen
VGGT-$\Omega$ features for change detection. It combines camera tokens with patch features through
MLPs and applies cross-attention between image collections
before DPT decoding. Instead, we explicitly
align features using the backbone's predicted depth and cameras, avoiding additional cross-attention modules. Our architecture requires only 4.37M trainable parameters,
compared with 226M parameters in Argos's
camera-reader and cross-attention modules, excluding
its decoder (estimated from Appendix A.1).

\subsection{Visual geometry foundation models}

Recent feed-forward 3D reconstruction models have emerged as an alternative to traditional optimization-based pipelines, directly inferring scene geometry from unposed RGB images. DUSt3R \cite{wang2024dust3r} introduced dense 3D point map regression from image pairs, while MASt3R \cite{leroy2024mast3r} extended this framework with learned local descriptors for robust image matching. Subsequent models, such as Fast3R~\cite{yang2025fast3r}, MUSt3R~\cite{cabon2025must3r}, VGGT~\cite{wang2025vggt}, $\pi^3$~\cite{wang2026pi3}, and Depth Anything~3~\cite{depthanything3}, jointly process multiple views in a single forward pass, predicting geometrically consistent representations without requiring iterative global alignment or refinement.
Beyond reconstruction, these models' geometry-aware features have also proven useful for downstream tasks such as non-rigid point tracking and novel-view synthesis~\cite{wang2025vggt}.

\paragraph{VGGT-$\mathbf{\Omega}$} The VGGT-$\Omega$~\cite{wang2026vggt} architecture extends VGGT~\cite{wang2025vggt} by introducing a DINOv3~\cite{simeoni2025dinov3}-initialized encoder, a transformer aggregator featuring register-based cross-frame attention, and a simplified dense prediction head, alongside larger-scale training. The model jointly predicts camera parameters, depth, and confidence estimates from one or multiple views. Its learned intermediate representations capture complementary information: the DINOv3-initialized image-encoder features capture single-image visual information, whereas the aggregator features incorporate information from multiple views. In VGGT-$\Delta$, we exploit the geometry predicted by VGGT-$\Omega$ and its intermediate representations for downstream change detection between images captured from different viewpoints.

\begin{figure*}[t]
    \centering
    \resizebox{\textwidth}{!}{%
        \input{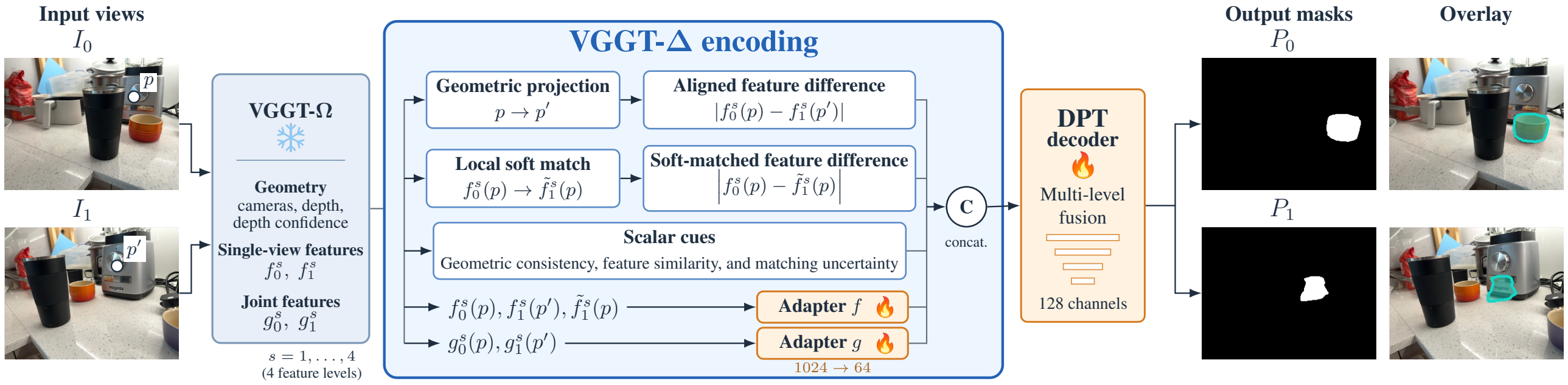}%
    }
    \caption{\textbf{VGGT-$\Delta$ overview.}
A frozen VGGT-$\Omega$~\cite{wang2026vggt} provides geometry, single-image features, and joint features for the input pair. At four feature levels ($s=1,\ldots,4$), geometry-aligned and locally soft-matched adapted source-target descriptors, feature differences, and scalar cues are concatenated into a change-detection representation. A shared DPT decoder~\cite{ranftl2021vision} fuses the four feature levels and predicts change masks for both views. Only the adapters and decoder are trained (4.37M trainable parameters). Example from RC-3D~\cite{sachdeva2023change} (part2\_002).}
    \label{fig:method}
\end{figure*}

\section{Methodology}
\label{sec:method}

\subsection{KC-3D-Hard synthetic scene change dataset}
\label{sec:hard}

We introduce KC-3D-Hard, a new synthetic change detection dataset generated with Kubric~\cite{greff2021kubric}, which extends \mbox{KC-3D}~\cite{sachdeva2023change} beyond object removals to cover a wider range of change scenarios, including object movement, replacement (substituting one object for another), and objects whose shape changes strongly between views (e.g. hinged-doors). See examples in Fig.~\ref{fig:hard_examples} in the supplementary material.
KC-3D-Hard also includes small and thin objects.
Changes can appear above or below the geometric horizon
and occur at multiple locations. Camera configurations range from identical poses to large viewpoint changes. Lighting, shadows, and environmental appearance may vary between views without being labeled as object changes. We also include unchanged scenes with empty change masks.

Each pair contains two RGB images and a binary change mask for each view. For removals, we label the object in one view and the visible region it would occupy in the other view. For movement, replacement, and door motion, the masks cover the changed objects in each view.

KC-3D-Hard consists of 6,415 image pairs from 5,800 synthetic scenes, split into 4,811 training, 854 validation, and 750 test pairs (Tab.~\ref{tab:dataset} in supplementary material).

During development, we observed that oversampling certain KC-3D-Hard subsets degraded validation performance. We therefore adopted sampling rates of 84\% for KC-3D and 16\% for KC-3D-Hard in our training mixture.

\subsection{\texorpdfstring{VGGT-$\Delta$}{VGGT-Delta}}

VGGT-$\Delta$ is a single end-to-end model that jointly processes a pair of RGB images, $I_0$ and $I_1$, and returns a change probability map for each image, $P_0$ and $P_1$, respectively. Starting from a single frozen 3D foundation backbone, we add trainable feature adapters and a DPT decoder~\cite{ranftl2021vision} to predict changes between the two images, as shown in Fig.~\ref{fig:method}. We describe the prediction $P_0$ for $I_0$ using $I_1$ as reference; the same head predicts $P_1$ with reversed image roles.

We adopt a frozen VGGT-$\Omega$ \cite{wang2026vggt} backbone to estimate depth maps $D_0, D_1$, camera intrinsics $K_0, K_1$, camera poses and depth confidence. In addition to these geometry outputs, we extract single-image features $f_0^s,f_1^s$ from VGGT-$\Omega$'s DINOv3-initialized image encoder, and joint features $g_0^s,g_1^s$ from its aggregator immediately after cross-frame attention. The joint features encode information from both views. All features are extracted at four levels, $s=1,\ldots,4$, corresponding to layers 4, 11, 17 and 23 of both the image encoder and the cross-view aggregator.

The extracted features and predicted geometry are combined into a change-detection representation (\mbox{VGGT-$\Delta$} encoding stage in Fig.~\ref{fig:method}), which is then processed by the DPT decoder. The change-detection representation is constructed by comparing information across viewpoints. To this end, we establish geometric correspondences between the two images using the predicted depth, camera intrinsics and poses. For a patch center $\mathbf{p} = (p_x, p_y)$ in $I_0$, we compute its 3D position $\mathbf{X}$ and its projection $\mathbf{p'}$ in $I_1$:
\begin{equation}
\begin{aligned}
\mathbf{X} &= D_0(\mathbf{p})K_0^{-1} \mathbf{\bar p},\\
\mathbf{p'} &= \pi\!\left(K_1(R\mathbf{X}+\mathbf{t})\right),
\end{aligned}
\label{eq:alignment}
\end{equation}
where $\mathbf{\bar p}=(p_x,p_y,1)^\top$ denotes $\mathbf{p}$ in homogeneous coordinates, $D_0(\mathbf{p})$ is the predicted depth at $\mathbf{p}$ and $K_0, K_1$ are the camera intrinsic matrices. The rotation $R$ and translation $\mathbf{t}$ denote the relative transformation from camera 0 to camera 1 obtained from the camera poses, and $\pi(x,y,z)=(x/z,y/z)$. We use bilinear interpolation to sample depth and features at non-integer coordinates.

\begin{table}[t]
\centering
\small
\setlength{\tabcolsep}{4pt}
\caption{\textbf{Incremental architecture ablation.} \mbox{Validation set AP$_{50}$}.}
\label{tab:architecture_ablation}
\begin{tabular*}{\columnwidth}{@{\extracolsep{\fill}}lrrr@{}}
\toprule
Method & KC-3D & KC-3D-Hard & Mean \\
\midrule
Adapters only & 89.77 & 39.79 & 64.78 \\
Feature diff. + adapters & 89.34 & 42.22 & 65.78 \\
Full model & \textbf{89.99} & \textbf{43.24} & \textbf{66.61} \\
\bottomrule
\end{tabular*}
\end{table}

\paragraph{Feature adapters}
We begin building our change-detection representation by adapting VGGT-$\Omega$ features for change detection. At each patch and feature level $s$, five feature vectors are used. Three are derived from the single-image DINOv3-initialized encoder: the source descriptor $f_0^s(\mathbf{p})$, the aligned target descriptor $f_1^s(\mathbf{p}')$, and a local soft match descriptor $\tilde f_1^s(\mathbf{p})$. The other two feature vectors are $g_0^s(\mathbf{p})$ and $g_1^s(\mathbf{p}')$, corresponding to the source and aligned target descriptors from the joint aggregator.

The local soft-matched descriptor $\tilde f_1^s(\mathbf{p})$ is obtained as a similarity-weighted average of target descriptors within a $5\times5$ window around the projected location $\mathbf{p}'$:
\begin{equation}
\begin{aligned}
\alpha_\mathbf{q}^s
&= \operatorname{softmax}_{\mathbf{q}\in\mathcal N(\mathbf{p}')}
\left(\frac{f_0^s(\mathbf{p})^\top f_1^s(\mathbf{q})}{\tau}\right),\\
\tilde f_1^s(\mathbf{p})
&= \operatorname{norm}\!\left(
\sum\nolimits_{\mathbf{q}\in\mathcal N(\mathbf{p}')} \alpha_\mathbf{q}^s f_1^s(\mathbf{q})
\right),
\end{aligned}
\label{eq:softmatch}
\end{equation}
where $\mathcal N(\mathbf{p}')$ denotes the valid candidate locations in the local window, $\alpha_\mathbf{q}^s$ is the soft matching weight assigned to candidate $\mathbf{q}$ at feature level $s$, $\tau=0.07$ is the softmax temperature, and $\operatorname{norm}$ denotes L2-normalization.

We L2-normalize each vector and reduce it from 1,024 to 64 channels using a trainable single-layer MLP adapter consisting of layer normalization, a linear projection, and GELU activation. At each feature level, one adapter is shared by the single-image features, and a separate adapter is shared by the joint features, as shown in Fig.~\ref{fig:method}.

\paragraph{Feature differences}
The VGGT-$\Delta$ change-detection representation is further enriched by concatenating feature differences, a common practice in change detection~\cite{daudt2018fully}. Adding feature differences improves validation AP$_{50}$ by one percentage point over using adapted features alone (Tab.~\ref{tab:architecture_ablation}). At each feature level $s$, we compare the source descriptor $f_0^s(\mathbf{p})$ from the single-image encoder with its aligned target descriptor $f_1^s(\mathbf{p'})$ and a local soft match $\tilde f_1^s(\mathbf{p})$ to account for small alignment errors:
\begin{equation}
\begin{aligned}
d_{\mathrm{aligned}}^s(\mathbf{p})
&= \left| f_0^s(\mathbf{p})- f_1^s(\mathbf{p}')\right|,\\
d_{\mathrm{soft}}^s(\mathbf{p})
&= \left| f_0^s(\mathbf{p})-\tilde f_1^s(\mathbf{p})\right|,
\end{aligned}
\label{eq:feature_diffs}
\end{equation}
where L2-normalization is applied to all descriptors.

Finally, we complement the change-detection representation with 17 additional scalar cues that explicitly capture cross-view consistency and matching uncertainty.

\paragraph{Scalar cues}
We first introduce eight geometry-based scalars to assess cross-view consistency. To measure depth agreement, we compare the transformed point's depth in \mbox{camera 1}, $z'=(R\mathbf{X}+\mathbf{t})_z$, with the depth predicted at its projected location, $D_1(\mathbf{p}')$:
\begin{equation}
r = \operatorname{clip}\!\left(
\frac{\log(z'/D_1(\mathbf{p}'))}{\log 4},-1,1
\right).
\end{equation}
This residual $r$ is zero for equal depths and saturates at $+1$ and $-1$ for depth ratios of $4$ and $1/4$, respectively. We retain its positive and negative parts as two separate non-negative cues, $\max(r,0)$ and $\max(-r,0)$, to distinguish the direction of depth disagreement. We also include the source depth confidence at $\mathbf{p}$, the target depth confidence at $\mathbf{p}'$, and a projection-validity flag, set to 1 if $\mathbf{p}'$ falls inside the image
and the depth and confidence values are valid. We use three displacement cues: the horizontal and vertical offsets from $\mathbf{p}$ to $\mathbf{p}'$, normalized by image width and height, and the Euclidean norm of the resulting 2D displacement vector.

The remaining nine scalar cues capture visual similarity and local matching uncertainty. To measure feature similarity, we use the cosine residual between single-image features
\begin{equation}
\rho(a,b)=\frac{1-a^\top b}{2},
\label{eq:cosine_residual}
\end{equation}
where $a$ and $b$ are L2-normalized descriptors. At each feature level $s$, we compare the source descriptor $f_0^s(\mathbf{p})$ with three target descriptors: the aligned descriptor $f_1^s(\mathbf{p}')$, the most similar descriptor in the $5 \times 5$ window around $\mathbf{p}'$, and the locally soft-matched descriptor $\tilde f_1^s(\mathbf{p})$. Using only the deepest selected feature level $s=4$, we compute the minimum cosine residual between the source descriptor $f_0^4(\mathbf{p})$ and all descriptors in the target feature map $f_1^4$, allowing the model to identify similar features outside of the local window and distinguish movement from disappearance.

To characterize local matching uncertainty, we use the local matching distribution defined by the weights $\alpha_\mathbf{q}^s$ in Eq.~\eqref{eq:softmatch}. To this end, we compute the weighted mean offset of all candidate locations in the local window:
\begin{equation}
\mu^s = \sum\nolimits_{\mathbf{q}\in\mathcal N(\mathbf{p}')} \alpha_\mathbf{q}^s\,\delta_\mathbf{q},
\label{eq:weighted_local_offsets}
\end{equation}
where $\delta_\mathbf{q}$ is the candidate's offset from the window center, normalized by the radius of the window. The final five cues are the horizontal and vertical components $\mu_x^s$, $\mu_y^s$, their Euclidean norm $\|\mu^s\|_2$, the entropy of the matching weights normalized by $\log|\mathcal N(\mathbf{p}')|$, and the fraction of valid local candidates $|\mathcal N(\mathbf{p}')|/25$.

These additional cues further improve performance, yielding the best validation results with the full model (Tab.~\ref{tab:architecture_ablation}).

\paragraph{DPT decoder}
The adapted feature vectors, feature differences, and scalar cues are concatenated to obtain a final change-detection representation of 2,385 channels for each feature level. We train a DPT decoder~\cite{ranftl2021vision}, which projects each level $s$ to 128 channels, progressively fuses the resulting feature maps from coarse to fine, and predicts a full-resolution change probability map. 

VGGT-$\Delta$ contains only 4.37M trainable parameters, corresponding to the feature adapters and the DPT decoder, while the 1.14B-parameter VGGT-$\Omega$ backbone is frozen. We train the model using weighted binary cross-entropy and a smoothed foreground Dice loss~\cite{milletari2016vnet}:
\begin{equation}
\mathcal L =
\mathcal L_{\mathrm{WBCE}}(P,Y)
+1-\frac{2\sum PY+1}{\sum P+\sum Y+1},
\label{eq:loss}
\end{equation}
where $P$ and $Y$ contain the predicted probabilities and ground-truth masks for both views. The loss is computed over all pixels in each pair and averaged across pairs. To account for class imbalance, we fix the foreground (changed-pixel) BCE weight to the square root of the unchanged-to-changed pixel ratio in the training mixture.

At inference time, we localize changes in 3D by back-projecting pixels selected by the predicted masks using the estimated depths and cameras, as illustrated in Fig.~\ref{fig:teaser}.

\section{Experiments}
\label{sec:experiments}
\begin{figure*}[t]
    \centering
    \includegraphics[width=\textwidth]{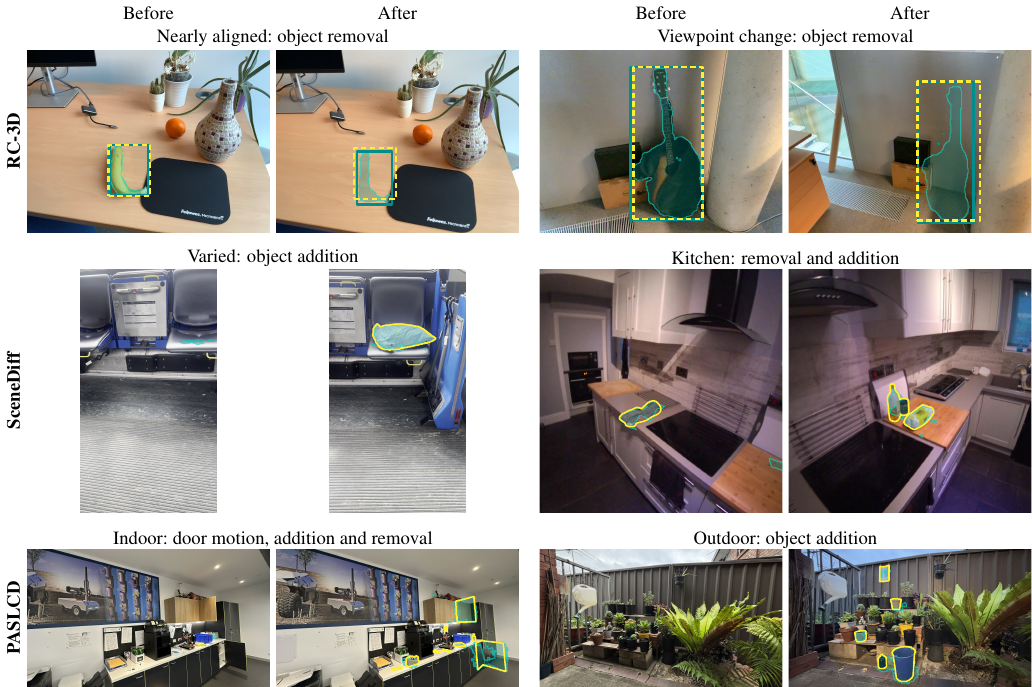}
    \caption{\textbf{Qualitative results on real scene benchmarks.}
    RC-3D shows two-view inference, using the displayed images. SceneDiff and PASLCD show multi-view inference, combining predictions across multiple image pairs, although only one view per scene state is displayed.
    \marker{teal!35}{Teal} denotes VGGT-$\Delta$ predictions and \marker{yellow!60}{yellow} denotes ground truth.
    RC-3D includes predicted (solid) and ground-truth (dashed) boxes.}
    \label{fig:real_qualitative}
\end{figure*}

\begin{table*}[t]
\centering
\small
\setlength{\tabcolsep}{2.5pt}
\caption{\textbf{Two-view change detection results} (\%).
On RC-3D, Pres./Abs. denote object-presence/absence views, while Both pools detections from both images.
$^\dagger$ Published; unmarked results are evaluated by us.
$^*$ Requires ground-truth depth.}\label{tab:pairwise}\label{tab:paslcd_pairwise}
\begin{tabular*}{\textwidth}{@{\extracolsep{\fill}}lcccccccccccccc@{}}
\toprule
 & \multicolumn{2}{c}{KC-3D AP$_{50}$ $\uparrow$} & \multicolumn{6}{c}{RC-3D AP$_{50}$ $\uparrow$} & \multicolumn{6}{c}{PASLCD mIoU $\uparrow$} \\
\cmidrule(lr){2-3}\cmidrule(lr){4-9}\cmidrule(lr){10-15}
 & Original & Hard & \multicolumn{3}{c}{Standard} & \multicolumn{3}{c}{Nearly aligned} & \multicolumn{3}{c}{Captured} & \multicolumn{3}{c}{Rendered} \\
\cmidrule(lr){4-6}\cmidrule(lr){7-9}\cmidrule(lr){10-12}\cmidrule(lr){13-15}
Method & & & Both & Pres. & Abs. & Both & Pres. & Abs. & Mean & Indoor & Outdoor & Mean & Indoor & Outdoor \\
\midrule
CYWS & 87.00$^\dagger$ & 7.11 & 14.00$^\dagger$ & -- & -- & 88.01 & 91.52 & 84.74 & 10.30 & 4.43 & 16.17 & 27.30$^\dagger$ & 32.90$^\dagger$ & 21.70$^\dagger$ \\
CYWS-3D & 69.00$^{\dagger *}$ & 3.13 & 41.00$^\dagger$ & -- & -- & 75.84 & 80.58 & 71.77 & 7.96 & 2.91 & 13.02 & 20.10$^\dagger$ & -- & -- \\
SceneDiff & 35.74 & 4.78 & 65.30$^\dagger$ & 72.30$^\dagger$ & 59.10$^\dagger$ & 80.99 & 82.58 & 79.43 & 30.63 & 24.51 & 36.75 & 40.01 & 37.96 & 42.07 \\
Qwen3.8-27B & 1.05 & 12.66 & 40.77 & 83.43 & 2.01 & 87.24 & 92.96 & 80.79 & 30.60 & 22.15 & 39.05 & 23.39 & 17.56 & 29.22 \\
\midrule
VGGT-$\Delta$ (Ours)& \textbf{89.79} & \textbf{43.48} & \textbf{86.42} & \textbf{98.92} & \textbf{69.35} & \textbf{94.25} & \textbf{98.52} & \textbf{89.11} & \textbf{40.23} & \textbf{33.11} & \textbf{47.34} & \textbf{47.69} & \textbf{44.79} & \textbf{50.59} \\
\bottomrule
\end{tabular*}
\end{table*}

\subsection{Training}
We train our model for one epoch, entirely on synthetic data (KC-3D and KC-3D-Hard), while keeping the VGGT-$\Omega$ backbone frozen. During this epoch, the model sees 81,856 image pairs, resulting in 10,232 AdamW \cite{loshchilov2019decoupled} updates with an effective batch size of eight. We use a learning rate and weight decay of $10^{-4}$, a cosine schedule, and a BCE positive weight of 7.68 computed from the sampled training data.

We follow VGGT-$\Omega$'s pre-processing, resizing each image to approximately $512^2$ pixels, with dimensions rounded to multiples of 16. During training, we swap the two images and their corresponding masks with probability 0.5 to reduce bias from associating image order with object presence or absence, as is the case for object-removal pairs in KC-3D.

\subsection{Test benchmarks}
\label{sec:benchmarks}

We evaluate VGGT-$\Delta$ on two synthetic and three real scene benchmarks.
KC-3D~\cite{sachdeva2023change} contains synthetic object removals under viewpoint changes. KC-3D-Hard additionally covers synthetic object movement, replacement, hinged-door motion, and unchanged scenes, as described in Sec.~\ref{sec:hard}. \mbox{RC-3D}~\cite{sachdeva2023change} contains real object removals and is evaluated in two settings: standard pairs with viewpoint changes and nearly aligned pairs depicting the same 100 scene changes.

PASLCD~\cite{galappaththige2025multi} contains ten real scenes, split equally between indoor and outdoor environments, under consistent and varied lighting conditions. Each scene provides pre-change and post-change images from different viewpoints. Ground-truth masks are provided only for the post-change images and annotate object and surface changes, including former object locations, spills, and color changes.

SceneDiff~\cite{wu2026scenediff} provides pairs of videos recorded before and after changes, along different camera trajectories. It contains a Varied subset of indoor and outdoor scenes, and a Kitchen subset of egocentric cooking videos. Masks annotate changed objects wherever they are visible: removed objects in the before sequence, added objects in the after sequence, and moved objects in both.

\subsection{Evaluation metrics}
We follow each benchmark's evaluation protocol, reporting bounding-box AP$_{50}$ (Average Precision at IoU 0.5) on detection benchmarks (KC-3D, KC-3D-Hard, RC-3D) and foreground IoU variants on segmentation benchmarks (PASLCD, SceneDiff).

For detection, we compute AP$_{50}$, as in CYWS~\cite{sachdeva2023change2d} and CYWS-3D~\cite{sachdeva2023change}. Within each image, predictions are processed in decreasing confidence. A prediction is a true positive if its highest-overlap ground-truth box has IoU $\geq 0.5$ and has not already been matched, otherwise it is a false positive. Detections are then pooled across images and ranked globally by confidence to compute the area under the precision-recall curve:
\begin{equation}
\mathrm{AP}_{50}
=
\sum\nolimits_{k=1}^{N}
(r_k-r_{k-1})\max_{j\geq k}p_j,
\end{equation}
where $p_k$ and $r_k$ are precision and recall after the first $k$ detections, $N$ is the number of detections, and $r_0=0$.

For segmentation, we follow the IoU (Intersection over Union) implementations in PASLCD~\cite{galappaththige2025multi} and SceneDiff~\cite{wu2026scenediff}. Let $I_i$ and $U_i$ denote the intersection and union pixel counts of the predicted and ground-truth change masks for image $i$. PASLCD computes foreground IoU for each of its 500 test images and averages the resulting scores:
\begin{equation}
\mathrm{mIoU}_{\mathrm{PASLCD}}
=
\frac{1}{500}\sum_{i=1}^{500}\frac{I_i}{U_i}.
\end{equation}
SceneDiff instead aggregates the intersection and union pixel counts across all frames from both sequences in each subset $\mathcal{S}$, then computes a single foreground IoU:
\begin{equation}
\mathrm{IoU}_{\mathcal{S}}
=
\frac{\sum_{i\in\mathcal{S}} I_i}
     {\sum_{i\in\mathcal{S}} U_i}.
\end{equation}

Note that on PASLCD each image contributes equally to the metric, while on SceneDiff larger foreground union images contribute more to the final score.

\subsection{Two-view change detection}
\label{sec:pairwise}

We benchmark VGGT-$\Delta$ in both two-view and multi-view change detection settings. In the two-view setting, we focus on methods with publicly available code that can operate directly on two unposed RGB images, without a pre-built scene representation. We compare VGGT-$\Delta$ with CYWS~\cite{sachdeva2023change2d}, CYWS-3D~\cite{sachdeva2023change}, and SceneDiff~\cite{wu2026scenediff} in its two-image setting. We also evaluate Qwen3.8-27B \cite{qwen38}, a Vision Language Model (VLM), as a zero-shot predictor of change boxes in both images. The prompt, output processing, and evaluation details are provided in the supplementary material (Sec.~\ref{sec:vlm}).

\paragraph{Bounding-box benchmarks}
On KC-3D, KC-3D-Hard, and RC-3D, we extract a bounding box around every 4-connected component after thresholding VGGT-$\Delta$'s output probability maps. Each box is scored by the mean of the top 25\% pixel probabilities within its component. We select the probability detection threshold by maximizing validation AP$_{50}$, using KC-3D validation for both KC-3D and RC-3D to preserve the synthetic-to-real generalization setting. KC-3D-Hard instead uses its own validation split.

VGGT-$\Delta$ achieves the highest AP$_{50}$ across the evaluated bounding-box detection benchmarks (Tab.~\ref{tab:pairwise}), reaching 89.79 on KC-3D. KC-3D-Hard remains challenging for all evaluated methods: despite being a controlled synthetic dataset, our model reaches 43.48, even though we trained on this dataset, while the baselines obtain at most 12.66. On RC-3D standard pairs, VGGT-$\Delta$ achieves 86.42 AP$_{50}$, improving over SceneDiff, the previous SOTA, by 21.12 points, and reaches 94.25 on nearly aligned pairs. Localizing the former object location remains the more difficult task: absent-view AP$_{50}$ increases from 69.35 on standard pairs to 89.11 on nearly aligned pairs, while present-view AP$_{50}$ is close to 99 in both settings.
Qwen3.8-27B struggles most with unaligned
images, particularly when localizing removed objects (RC-3D Abs.).
Its low performance on KC-3D reflects both frequent empty predictions
and inaccurate localization.

\paragraph{PASLCD}
This is a multi-view change segmentation benchmark with a collection of pre-change images and post-change test images for each scene. For two-view evaluation, we introduce two settings: forming one pair per test image using either a captured or a rendered pre-change image. In the Captured setting, we select the pre-change photograph with the highest COLMAP~\cite{schoenberger2016sfm, schoenberger2016mvs}-track overlap with the test image. In the Rendered setting, we render a 3D Gaussian reconstruction of the pre-change scene at the test camera, following the original two-view evaluation setup from PASLCD~\cite{galappaththige2025multi}.

For moved objects, PASLCD's post-change masks include both their former and current locations. We therefore combine VGGT-$\Delta$'s predictions from both views in the post-change image. For captured pairs, we project the pre-change probabilities using the depths, intrinsics, and camera poses predicted by VGGT-$\Omega$, then take their pixelwise maximum with the post-change probabilities. For rendered pairs, the images are aligned, so we take this maximum directly.

As PASLCD provides no annotated validation split, we select a single mask threshold on SceneDiff validation data and keep it fixed across all scenes. For SceneDiff, we use the authors' released configuration tuned for PASLCD, including separate SAM settings for indoor and outdoor scenes~\cite{scenediff_paslcd}. For CYWS, CYWS-3D, and Qwen3.8-27B, we convert box detections into filled binary masks.

VGGT-$\Delta$ reaches 40.23\% and 47.69\% mIoU with captured and rendered inputs, improving over pairwise SceneDiff by 9.60 and 7.68 points on the same image pairs (Tab.~\ref{tab:pairwise}). Note that our rendered-pair result also slightly exceeds SceneDiff's published multi-view score of 47.30\% (Tab.~\ref{tab:multiview}).

\begin{table}[t]
\centering
\small
\setlength{\tabcolsep}{2pt}
\caption{\textbf{Multi-view change detection results} (\%).
$^\dagger$ Published.}
\label{tab:multiview}
\begin{tabular*}{\columnwidth}{@{\extracolsep{\fill}}lccccc@{}}
\toprule
 & \multicolumn{3}{c}{PASLCD mIoU $\uparrow$} & \multicolumn{2}{c}{SceneDiff IoU $\uparrow$} \\
\cmidrule(lr){2-4}\cmidrule(lr){5-6}
Method & Mean & Indoor & Outdoor & Varied & Kitchen \\
\midrule
SceneDiff & 47.30$^\dagger$ & 46.50$^\dagger$ & \textbf{48.00}$^\dagger$ & 39.10$^\dagger$ & 20.80$^\dagger$ \\
VGGT-$\Delta$ (Ours) & \textbf{49.86} & \textbf{53.11} & 46.60 & \textbf{49.33} & \textbf{38.32} \\
\bottomrule
\end{tabular*}
\end{table}

\subsection{Multi-view change detection}
\label{sec:multiview}

We extend our pairwise method to multi-view inputs and compare with SceneDiff's full pipeline~\cite{wu2026scenediff} on PASLCD and SceneDiff-Varied/Kitchen. VGGT-$\Delta$ predicts change maps independently for each image pair. Multi-view inference therefore requires two steps: forming pairs between the pre-change and post-change sequences, and fusing their predictions into one change map per evaluated image. 

We follow SceneDiff's pair-selection strategy, jointly processing the pre-change and post-change images with $\pi^3$~\cite{wang2026pi3} to estimate camera poses and 3D points. Then, we measure overlap between images as the fraction of pixels that project onto valid depth in the other image. On SceneDiff, each image is paired with all images from the other sequence whose overlap exceeds 50\%, falling back to the highest-overlap partner if none passes this threshold. On PASLCD, we retain up to three pairs per image with the nearest camera centers.

For each image, we average its change probabilities from the selected pairs, using SceneDiff's validity and occlusion masks to determine which predictions contribute at each pixel. We then assign these probabilities to the $\pi^3$ 3D points and average them within 3D voxels, separately for the pre-change and post-change states. Each voxel's mean is assigned back to its image pixels, combining evidence across views of the same scene state.

We adapt our outputs to each benchmark's annotations for compatibility. KC-3D and KC-3D-Hard labels for removed objects include former object locations (which our model is trained to predict), whereas SceneDiff labels only include visible changed objects. To suppress predictions at former object locations, which lie on the background of the scene, we use the depths and cameras predicted by VGGT-$\Omega$. For each pair, we suppress a changed pixel when its projection lies more than 5\% behind the estimated target surface and the corresponding target pixel is also predicted as changed.

For PASLCD, we follow the convention described in Sec.~\ref{sec:pairwise}. After aggregating and thresholding the predicted change probabilities, we collect the $\pi^3$ 3D points marked as changed across all pre-change views. We project them into each post-change image and add those pixels to its predicted change mask. Mask thresholds are selected on SceneDiff's validation split, using Kitchen and Varied separately for SceneDiff evaluation and pooling both subsets for PASLCD.

VGGT-$\Delta$ reaches 49.33\% and 38.32\% foreground IoU on SceneDiff's Varied and Kitchen scenes, improving over SceneDiff by 10.23 and 17.52 points (Tab.~\ref{tab:multiview}). On PASLCD, we reach 49.86\% mIoU, improving over SceneDiff by 2.56 points. This improvement comes from indoor scenes (53.11\% versus 46.50\%); SceneDiff retains the higher outdoor score (48.00\% versus 46.60\%). Fig.~\ref{fig:real_qualitative} shows VGGT-$\Delta$ predicted changes in two-view and multi-view settings across indoor and outdoor scenes with different viewpoints and levels of clutter.

\section{Limitations}
Despite its strong change localization performance, VGGT-$\Delta$ does not always recover the full extent of a change, particularly for small or thin structures. Former object localization remains challenging, even when the object itself is detected.

Results depend on the threshold used to obtain binary change masks. Lowering this threshold can recover weak change responses and improve coverage, but may introduce false positives. We select thresholds on validation data, but note that transfer to new domains may require recalibration.

Repeated objects can also be difficult to distinguish. Under large viewpoint changes, similar instances may look like valid matches, making it unclear which one has changed.
\section{Ablation studies}
\label{sec:ablation}

\begin{table}[t]
    \centering
    \small
    \setlength{\tabcolsep}{3pt}
    \caption{\textbf{Training-data and feature ablations.}
    Test set AP$_{50}$ (\%). All variants use the same VGGT-$\Omega$ estimated geometry, adapters, and decoder architecture. All models are trained for one epoch.}
    \label{tab:ablation}
    \begin{tabular*}{\columnwidth}{@{\extracolsep{\fill}}lrrrr@{}}
        \toprule
        Benchmark & KC-3D only & DINOv3 & DA3 & Ours \\
        \midrule
        KC-3D-Hard & 16.74 & 35.94 & 30.18 & \textbf{43.48} \\
        RC-3D (Standard) & 78.67 & 69.97 & 73.98 & \textbf{86.42} \\
        RC-3D (Nearly aligned) & 58.36 & 90.29 & 90.10 & \textbf{94.25} \\
        \bottomrule
    \end{tabular*}
\end{table}

We perform an ablation on the addition of KC-3D-Hard and the feature representation used for change
detection: VGGT-$\Omega$~\cite{wang2026vggt}, DINOv3~\cite{simeoni2025dinov3}, or Depth Anything 3 (DA3)~\cite{depthanything3}.

Training only on KC-3D already yields 78.67 AP$_{50}$ on RC-3D,
exceeding the strongest baseline, SceneDiff, by 13.37 points (Tab.~\ref{tab:ablation}).
However, further gains are possible by training on richer and
more diverse synthetic data. Adding KC-3D-Hard improves
performance on its held-out test split, as expected, but also
improves generalization to real images, with gains of 7.75 and
35.89 AP$_{50}$ points on standard and nearly aligned RC-3D,
respectively. The aligned setting shows large gains, possibly because KC-3D-Hard introduces aligned training pairs that are absent from KC-3D.

For the feature comparison, we replace both single-image
and joint VGGT-$\Omega$ features with independently extracted DINOv3 ViT-L/16 or DA3-Large-1.1 features, retaining
VGGT-$\Omega$ geometry. Both alternatives outperform the SceneDiff baseline on both RC-3D splits (Tab.~\ref{tab:pairwise} and Tab.~\ref{tab:ablation}), showing that the proposed architecture is compatible with visual representations from different foundation models. However, the VGGT-$\Omega$ features used in the final model (Ours in Tab.~\ref{tab:ablation}) perform best on all three datasets. 
\section{Conclusion}
\label{sec:conclusion}

We presented VGGT-$\Delta$, a method that detects changes
from two unposed RGB images and localizes them in 2D and 3D. We train a decoder and feature adapters on top of a frozen VGGT-$\Omega$ backbone, combining geometry-aligned single-image features and joint representations, solely on synthetic data.  We also introduced the KC-3D-Hard dataset, and showed that greater diversity
in synthetic training data leads to stronger generalization
to real scenes. VGGT-$\Delta$ surpasses prior state of the art
on multiple two-view and multi-view benchmarks without
target-data fine-tuning. These results show that
features learned for 3D reconstruction provide a
strong foundation for 3D change detection.

\section*{Acknowledgments}
This work was partially supported by Agencia Nacional de
Investigaci\'on e Innovaci\'on (ANII, Uruguay) under the graduate
scholarship POS\_NAC\_2023\_1\_177798, by the French-Uruguayan
cooperation program under grant number ECOS Sud U25E01, and by
IFUMI IRL-CNRS IFUMI-2030. Centre Borelli is also with Universit\'{e} Paris Cit\'{e}, SSA and INSERM.
HPC computing and storage resources were provided by GENCI
at IDRIS through grant R1001016831R1.
\section*{LLM Usage Statement} 
This work used OpenAI Codex to assist with code development and experimentation, and ChatGPT to assist with manuscript preparation. All technical decisions, experimental results, and scientific claims were reviewed and verified by the authors.

{
    \small
    \bibliographystyle{ieeenat_fullname}
    \bibliography{main}
}

\clearpage
\maketitlesupplementary
\appendix
\section{KC-3D-Hard details}
\begin{figure}[t]
    \centering
\includegraphics[width=0.45\textwidth]{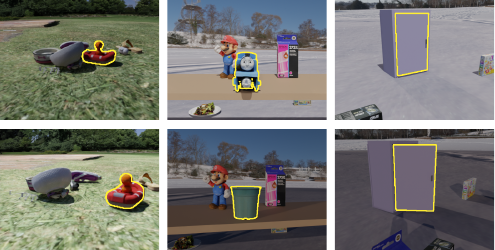}
\caption{\textbf{KC-3D-Hard examples.}
Left to right: object movement, replacement, and hinged-door motion.
Each column shows an image pair, with ground-truth change masks outlined in \marker{yellow!60}{yellow}.
} \label{fig:hard_examples}
\end{figure}

The KC-3D-Hard dataset covers challenging change scenarios beyond object removals, including object movement, replacement, and hinged-door motion, illustrated in Fig.~\ref{fig:hard_examples}. Images are rendered at $256\times256$ and $512\times512$ pixels. The dataset composition and splits are detailed in Table~\ref{tab:dataset}.

\begin{table}[t]
    \centering
    \small
    \setlength{\tabcolsep}{4pt}
    \renewcommand{\arraystretch}{1.1}
    \caption{KC-3D-Hard dataset composition.}
    \label{tab:dataset}
    \begin{tabular}{@{}lccc@{}}
        \toprule
        KC-3D-Hard change scenario & Train & Val. & Test \\
        \midrule
        {\renewcommand{\arraystretch}{0.85}
        \begin{tabular}[c]{@{}l@{}}
            \footnotesize Removal, movement,\\
            \footnotesize and unchanged scenes
        \end{tabular}}
            & 700 & 150 & 150 \\[0.25cm]
        {\renewcommand{\arraystretch}{0.85}
        \begin{tabular}[c]{@{}l@{}}
            \footnotesize Small objects, thin objects,\\
            \footnotesize doors, and replacements
        \end{tabular}}
            & 3,600 & 600 & 600 \\[0.25cm]
        {\renewcommand{\arraystretch}{0.85}
        \begin{tabular}[c]{@{}l@{}}
            \footnotesize Aligned and near-aligned\\
            \footnotesize camera variants
        \end{tabular}}
            & 511 & 104 & 0 \\
        \midrule
        Total image pairs & 4,811 & 854 & 750 \\
        \bottomrule
    \end{tabular}
\end{table}

\section{VLM Evaluation Details}
\label{sec:vlm}
\paragraph{Inputs and inference}
We evaluate Qwen3.8-27B in BF16 in a zero-shot setting.
The model receives two full RGB images, labeled \texttt{View 0} and
\texttt{View 1}, followed by the same prompt for every pair.
We enable thinking with medium reasoning
effort and allow up to 8,192 generated tokens per pair, including
reasoning and the final answer. We sample with temperature 1.0,
top-$p$ 0.95, and top-$k$ 20. \\

\paragraph{Prompt}
\begingroup\footnotesize
\begin{verbatim}
Compare view 0 and view 1 of the same scene at
different times. Find physical object changes,
allowing zero, one, or several changed objects.
Ignore differences caused only by camera viewpoint,
lighting, shadows, or occlusion. Do not infer
movement just from different image coordinates.

Use these box conventions in BOTH views:
- disappearance: box the object in the view where it
  is present, and the corresponding scene location
  where it would be in the view where it is absent.
- appearance: box the object in the view where it
  appears, and the corresponding scene location
  where it would be in the view where it is absent.
- movement: box the object exactly where it appears
  in each view. Do not include its old position in
  the other view's box or combine both positions
  into a box.

Localize each changed object independently in each
image, accounting for camera viewpoint. Boxes must
be tight. Coordinates are xyxy, normalized from 0 to
1000 relative to the full image in that view: [left,
top, right, bottom]. Each score is your confidence
from 0 to 1 that this is a real change correctly
localized in that view. Do not omit the absent-view
box for an appearance or disappearance.

Return only this JSON structure in your final
answer, without explanatory text:
{"changes": [{
"type": "appearance|disappearance|movement",
"view0": {"box": [0, 0, 1000, 1000], "score": 0.5},
"view1": {"box": [0, 0, 1000, 1000], "score": 0.5}}]}
The example coordinates illustrate the format, not a
suggested detection.
If there are no physical object changes, return
{"changes": []}.
\end{verbatim}
\endgroup

\paragraph{Output processing}
We parse the final JSON answer after the reasoning text, and map coordinates from $[0,1000]$ to image coordinates using
each view's width and height. Malformed or truncated answers are
treated as empty predictions, and the pairs remain in the evaluation.

\section{Training Details}
\label{sec:training_details}
We train VGGT-$\Delta$ on a single NVIDIA RTX 6000 Ada GPU,
processing two image pairs per microbatch and accumulating gradients
over four microbatches. Training for one epoch takes around 6\,h, excluding validation. Peak GPU memory allocated during training was 5.81\,GB.

\end{document}